\documentclass[letterpaper,10pt,journal]{IEEEtran}
\usepackage[T1]{fontenc}
\usepackage{amsmath,amssymb}
\usepackage{textcomp}
\usepackage{graphicx,array}
\usepackage{multirow}
\usepackage{stfloats}
\usepackage[nocompress]{cite}
\usepackage[hidelinks,bookmarksnumbered,unicode]{hyperref}
\usepackage{hypcap}
\newcommand{\HeadCell}[1]{\begingroup\renewcommand{\arraystretch}{1.08}%
  \begin{tabular}{@{}c@{}}#1\end{tabular}\endgroup}
\newcolumntype{L}[1]{>{\raggedright\arraybackslash}m{\dimexpr#1-2\tabcolsep\relax}}
\newcolumntype{C}[1]{>{\centering\arraybackslash}m{\dimexpr#1-2\tabcolsep\relax}}
\newcolumntype{R}[1]{>{\raggedleft\arraybackslash}m{\dimexpr#1-2\tabcolsep\relax}}
\usepackage{accsupp}
\newcommand{\ComposedLetter}[1]{%
  \BeginAccSupp{method=pdfstringdef,unicode,ActualText={#1}}#1\EndAccSupp{}}
\newtheorem{lemma}{Lemma}
\newtheorem{proposition}{Proposition}
\newtheorem{corollary}{Corollary}
\newcounter{algorithm}
\renewcommand{\IEEEQED}{\IEEEQEDopen}
\hypersetup{pdfauthor={Yanchong Xue, Wanting Zhang, Lingtao Yu, Guochao Zhang},
  pdftitle={How Close-Up Framing and Hold Time Constrain Anticipatory Motion in Robotic Endoscopy}}
\usepackage[protrusion=false]{microtype}
\begin{document}
\title{How Close-Up Framing and Hold Time Constrain\\
Anticipatory Motion in Robotic Endoscopy}
\author{\lineskip=\normallineskip%
  Yanchong~Xue\textsuperscript{1}, Wanting~Zhang\textsuperscript{1},
  Lingtao~Yu\textsuperscript{1,*}, and Guochao~Zhang\textsuperscript{2}\par
  \vspace{4pt}%
  {\small \textsuperscript{1}\,College of Mechanical and Electrical Engineering, Harbin Engineering University, Harbin 150001, China\\
    \textsuperscript{2}\,Department of Thoracic Surgery I, Hainan Cancer Hospital, Haikou 570312, China\\
    \textsuperscript{*}\,Corresponding author: \href{mailto:yulingtaohrbeu@163.com}{yulingtaohrbeu@163.com}\par}}
% Allow one baseline of the IEEEtran title space for the affiliation block.
\IEEEaftertitletext{\vspace{-1\baselineskip}}
\maketitle

\begin{abstract}
A robotic endoscope may need to move before an external cue identifies which grasper jaw to inspect. Two
crops of the same image can require different initial rotations. Because digital panning is rate-limited,
extending a close-up can exclude paths that otherwise meet the alignment deadline. Working backward from
both inspections, we identify feasible initial crop centers and construct a shared framing sequence until
the cue. Matching motion bounds with feasible trajectories yields the minimum initial rotation for a
required hold or the latest release within an angular budget. We screened 64 assemblies across four
closed-loop CoppeliaSim tasks with 13 calibrated viewpoints, selecting at most one crop pair per assembly.
In 17 assemblies, all with added occlusion and a late cue, shifting the crop center alone increased the
required rotation. Allowing a shorter hold reduced initial rotation by 1.94\textdegree{} on average. The
median hold reduction was 60~ms, and the minimum margin against image drift narrowed in 16 cases. Holding
the shifted crop one frame beyond the predicted limit ruled out every path within the original angular
budget. Releasing it at the limit restored the original camera trajectory and correction command for
either jaw in all 17 assemblies.%
\end{abstract}

\begin{IEEEkeywords}
Active vision, digital framing, motion planning, reachability analysis, robotic endoscopy.%
\end{IEEEkeywords}
\IEEEpeerreviewmaketitle

\section{Introduction}\label{sec:I}

\begin{figure}[!t]
\centering
\capstart
\includegraphics{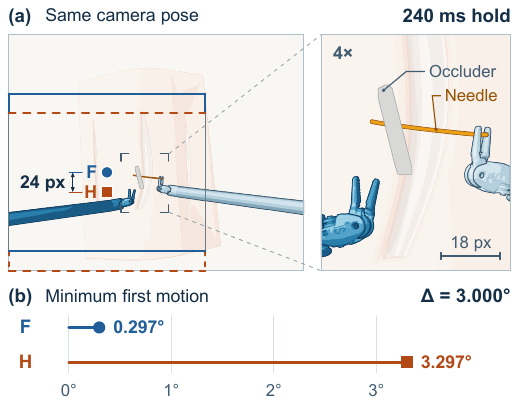}
\caption{Framing and initial rotation under added occlusion. (a) The inset shows the same calibrated
projection at 4$\times$. Distances are in source pixels (px). Viewed nearly edge-on, the curved needle
appears almost straight. (b) With 13 viewpoints and a 240~ms hold, the arm attained the lower bound for
each crop on both branches. F used the kinematic minimum as its angular budget. H had no additional cap.}
\label{FigCurvedNeedle}
\end{figure}

\IEEEPARstart{D}{uring} a simulated handoff, one grasper holds a curved needle while the other approaches
the exposed segment [Fig.~\ref{FigCurvedNeedle}(a)]. The rectangles show the upper crop (F) and lower crop
(H) of the same endoscopic image. Both keep the instrument tips in view for the required 240~ms. The
endoscope starts from the same pose in both cases, with the same 13~calibrated viewpoints available for
inspecting the receiving grasper. Yet shifting the crop center down by 24~source pixels increases the
minimum initial rotation by 3\textdegree{} [Fig.~\ref{FigCurvedNeedle}(b)]. Why should a change in framing
rule out a physical camera path?

An external cue specifies which of the receiving grasper's two jaws to inspect. A timely alignment
correction requires a fresh full-frame image of that jaw after the endoscope settles. Waiting for the cue
may leave too little time to reach a suitable viewpoint. The arm must then commit to an initial motion
that keeps both options open. The display imposes a second timing constraint. During the hold, the crop
center and magnification stay fixed as new frames arrive. Earlier release gives the controller more time
to pan and zoom at bounded rates without changing when the arm can start. A usable path must meet both the
arrival deadline and the image drift limit.

An endoscope controller can reposition the camera when a tracked instrument tip enters a predefined outer
zone of the image~\cite{Ref1,Ref2}. Camera motion can also depend on the position of a digital crop. In
autonomous filming, Carr et~al. \cite{Ref3} steer a robotic camera using feedback from a delayed virtual
camera to keep its crop in view. When several targets are possible, deferred-decision trajectory
optimization keeps them reachable along a common trajectory for as long as constraints
permit~\cite{Ref4,Ref5}. Here the task fixes both the cue time and the correction deadline. Given the
displayed crop and its required hold time, we seek the smallest rotation the arm must commit to before the
cue.

We use the minimum initial rotation for crop F in Fig.~\ref{FigCurvedNeedle} as the angular budget for
crop~H. If reframing time is decisive, releasing H at the predicted limit should restore the path used for
F. One additional frame should rule out every path within budget. We also test whether adding a suitably
placed viewpoint can eliminate the extra rotation while preserving the original hold time.

\begin{figure*}[!b]
\centering
\capstart
\includegraphics{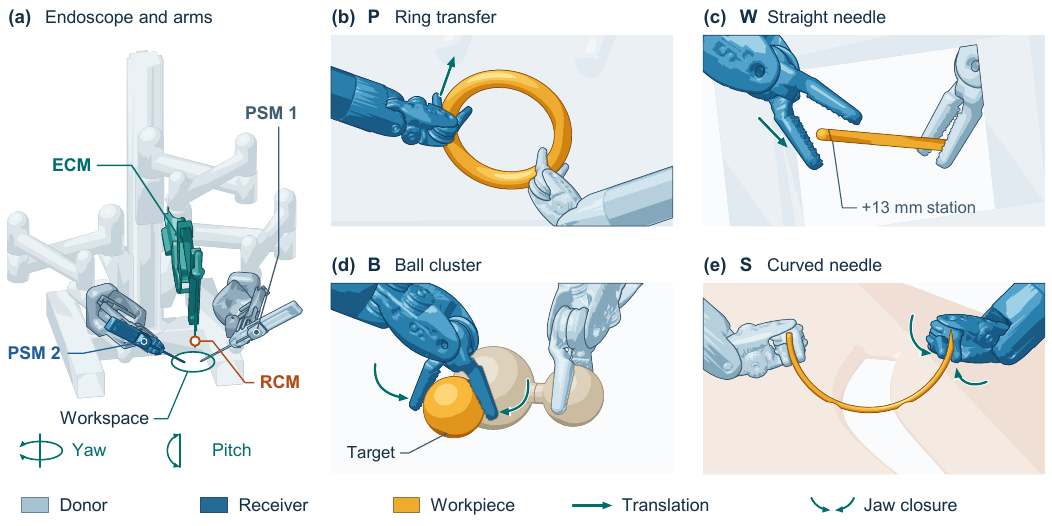}
\caption{Handoff geometry and correction directions. (a) The endoscopic camera manipulator (ECM), its
remote center of motion (RCM), and two patient-side manipulators (PSMs). (b)--(e) Independently scaled
external views reconstructed at the final inspection exposure of four separate runs. Arrows indicate the
direction of translation or jaw closure. The +13~mm label in~(c) locates the grasp site. Supplementary
Fig.~S1 and Table~S1 give the measurements and tolerances at first alignment.}
\label{FigHandoffTasks}
\end{figure*}

For each branching camera path, we derive the continuous set of initial crop centers from which both
inspections remain possible. A backward recursion identifies conflicting frame constraints or yields two
frame-by-frame crop sequences that agree until the cue. We test the predicted boundary with crop centers
just inside and outside it. For a given crop, the sets identify eligible paths. We bound initial rotation
over a continuous range of intermediate stops for each viewpoint pair. Trajectories that attain these
bounds establish the minimum initial rotation for a given hold time. The inverse query gives the latest
release within an angular budget. In four closed-loop CoppeliaSim tasks, we test the predicted release
frame and the frame immediately after it. We then use the bounds to decide when to start reframing before
handoff.

\section{Related Work}\label{sec:II}

Whether an endoscope moves can depend on which boundary an instrument tip crossed last. Gruijthuijsen
\textit{et~al.} \cite{Ref1} keep the view fixed as the tip leaves the target zone and enters a transition
zone. Crossing into the outer zone triggers recentering, which continues until the tip returns to the
target zone. Colan \textit{et~al.} \cite{Ref6} prioritize maintaining a remote center of motion over
centering a visual feature. Predictive control can narrow the admissible image region as uncertainty in
feature position grows~\cite{Ref7}. AutoCam~\cite{Ref8} uses feature geometry to plan an auxiliary
camera's pose and path subject to workspace and joint limits. In Fig.~\ref{FigCurvedNeedle}, both crops
meet the current viewing requirements at the same endoscope pose. Can one initial arm motion accommodate
both crops and either choice of jaw?

A controller can reframe the displayed view while the endoscope remains stationary~\cite{Ref9,Ref10}. In
robotic surgery, the estimated tool centroid~\cite{Ref11} can guide the choice of a source rectangle for a
fixed display area~\cite{Ref12}. For recorded video, Grundmann \textit{et~al.} \cite{Ref13} smooth the
virtual camera path while keeping each crop within its source frame. Carr \textit{et~al.} \cite{Ref3}
delay the virtual view to gain a short preview of the action. Their controller feeds the virtual camera's
pointing error back to the physical camera. Our controller inherits the center and width of the close-up
already on display. Each additional frame of the hold leaves less time to pan and zoom at the permitted
rates. Both inspections must remain possible with a common sequence of crops until the cue arrives. We
therefore work backward to find the initial centers that satisfy coverage and drift limits on both
branches.

The role of the shared motion depends on how the target becomes known. Elango \textit{et~al.} \cite{Ref4}
compute how long trajectories to different targets can coincide while keeping each target reachable.
Siahkali \textit{et~al.} \cite{Ref14} incorporate active sensing by favoring shared paths that help the
robot distinguish the targets sooner. In bimanual handover~\cite{Ref15,Ref16}, visually indistinguishable
states can require incompatible grasper corrections, imposing a lower bound on endoscope
travel~\cite{Ref17}. For the selected jaw, we likewise require one correction valid for all states
consistent with the images~\cite{Ref18}. The cue arrives at a prescribed time, and the arm must finish its
first leg even if the cue arrives midway. The decision is how much rotation to commit to in advance. For
the same handoff geometry, cue time, and correction requirements, we first vary the crop center at a fixed
hold time. We then fix the crop and the angular budget and ask how long the close-up can be maintained.

\section{From Close-Up Framing to Alignment}\label{sec:III}

\subsection{Handoff Tasks and Completion Criteria}

For the four tasks in Fig.~\ref{FigHandoffTasks}, we use the handoff geometry of~\cite{Ref17} and simulate
the da Vinci Research Kit~\cite{Ref19} in CoppeliaSim~\cite{Ref20,Ref21}. The endoscope pivots about a
remote center of motion~\cite{Ref22,Ref23} at fixed insertion depth and roll. The donor holds the
workpiece as the receiving grasper approaches~\cite{Ref24}. An assembly specifies the handoff geometry and
approach trajectory. The close-up must cover both instrument tips and the target region. The cue selects
one jaw for inspection (branch~L or R), but a single correction must align both jaws. We reset the scene
to the same configuration for each cue outcome.

\begin{figure*}[!b]
\vspace*{-4pt}
\centering
\capstart
\includegraphics{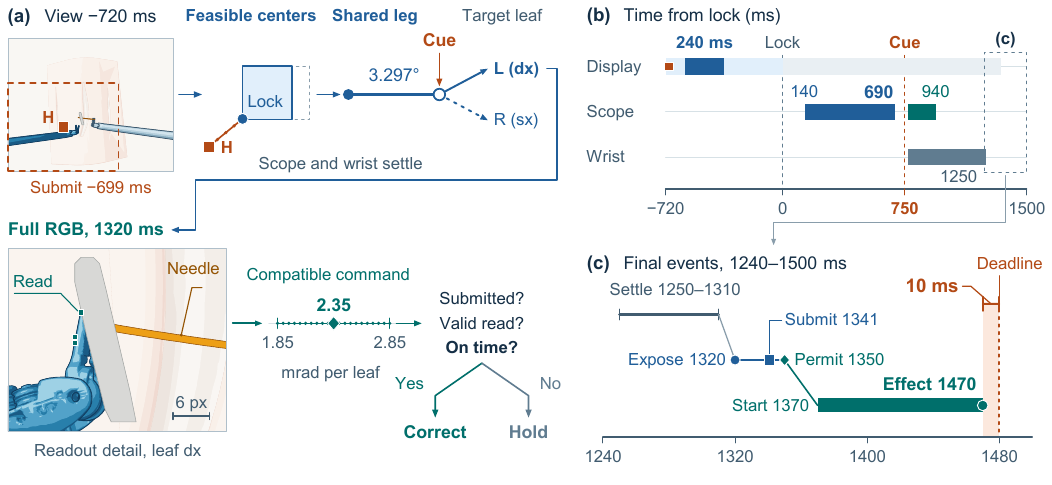}
\caption{From crop~H to a single correction in the curved-needle handoff. (a) Blue shading marks feasible
crop centers at lock. Each ``leaf'' is a grasper jaw. The simulator labels the jaws for branches L and R
as dx and sx, respectively. On branch~L, the controller reads the three marked pixels in the full frame.
(b) Display, endoscope, and wrist events share a simulation clock. (c) The expanded time scale shows the
9~ms from software submission to authorization. The correction takes effect 10~ms before the deadline.}
\label{FigInspectionTiming}
\end{figure*}

For the ring (P) \cite{Ref25} and straight needle (W), the receiver advances along its palm axis by the
commanded distance in millimeters [Fig.~\ref{FigHandoffTasks}(b) and~(c)]. Closure takes another 300~ms.
For the ball cluster (B) and curved needle (S) \cite{Ref26,Ref27}, both jaws rotate inward by the same
angle, specified in milliradians per jaw [Fig.~\ref{FigHandoffTasks}(d) and~(e)]. We check both jaw
clearances and task-specific alignment criteria at closure and for the next 200~ms. Assembly labels
combine task and index, as in S000.

\subsection{Display and Jaw Inspection}

The display and inspection images in Fig.~\ref{FigInspectionTiming}(a) come from the same endoscope.
During the hold, the controller applies the same crop to each new frame. Its center $y$ is relative to the
image center. We normalize rightward and downward offsets by image width and height, respectively. The
crop spans $b=2/3$ of each dimension, giving 1.5$\times$ magnification. We report panning in source pixels
and drift in display pixels. Pan and zoom limits apply between submissions. Panning can offset
drift~\cite{Ref13}. Seeing around an occluder requires a change of viewpoint~\cite{Ref10,Ref28}.

We screen 13~calibrated viewpoints per jaw. Templates for two offsets in receiver position or jaw opening
must differ at three or more pixels and meet a contrast threshold. Once the endoscope and receiver wrist
have been stationary for 60~ms, the controller compares a fresh, uncropped 360~$\times$~288
red--green--blue (RGB) image with the templates.

Authorization requires a valid reading and a submitted display frame. One command must accommodate every
offset consistent with the image and take effect by the deadline. For crop~H in Fig.~\ref{FigCurvedNeedle}
(S000), branch~L admits 1.85--2.85~mrad per jaw. The controller selects the midpoint, 2.35~mrad. We
evaluate the correction against the true offset.

\subsection{Time Available for Reframing and Motion}

The crop width becomes fixed at the lock frame, whose exposure defines time zero
[Fig.~\ref{FigInspectionTiming}(b)]. In S000, the endoscope acquires the handoff image at $-$720~ms. The
controller submits crop~H at $-$699~ms and selects a path at $-$690~ms. Frames~0 through 20 span $-$600~ms
to zero at 30~ms intervals. Holding through frame $j$ preserves $y$ and $b$ for at least $30j$~ms, leaving
$30(20-j)$~ms to pan and zoom to center $x$ and width fraction $a=5/6$ at lock. After lock, the center can
still move. For $j=8$, nine exposures span 240~ms and leave 360~ms to reframe.

The endoscope arm can start at 140~ms regardless of the hold time. In S000, the arm finishes its first leg
at 690~ms and waits for the cue at 750~ms. On branch~L, the endoscope and wrist start moving at 770~ms and
stop at 940 and 1250~ms, respectively. The controller submits the 1320~ms frame at 1341~ms and authorizes
correction at 1350~ms [Fig.~\ref{FigInspectionTiming}(c)]. The correction starts at 1370~ms and takes
effect at 1470~ms, 10~ms before the 1480~ms deadline. Both jaws remain aligned through 1670~ms.

\subsection{Feasible Crop Centers and Initial Rotation}

At lock, policy $\pi$ commits the arm to a first leg from the initial yaw--pitch coordinates $o$ to a
common stop $z$ chosen from a continuous region. The cost $C_{\pi}=\lVert z-o\rVert_{2}$ measures the
entire initial rotation in degrees. Setting $z=o$ lets the arm wait for the cue. The second leg toward the
selected viewpoint $p_{\mathrm{L}}$ or $p_{\mathrm{R}}$ requires both arrival at $z$ and receipt of the
cue at time $\tau$.

A causal policy prescribes the same motion and framing for identical observation
histories~\cite{Ref29,Ref30}. Both branches therefore share one sequence of crops until the cue. In
Fig.~S2(a), each branch alone admits a crop sequence, yet the two sets of feasible centers at the last
shared frame are disjoint.

Fix the assembly, admissible viewpoints, timing, crop widths, and error margins. Let $\Omega$ include both
cue outcomes and all modeled states consistent with the observations. For $\omega\in\Omega$, let
$\Pi_{\omega}(y,j)$ denote the causal policies meeting the display, motion, and inspection requirements
for initial center $y$ and hold index $j$. Under angular budget $\beta$, the set of feasible initial crop
centers $V_{\beta}(j)$ satisfies
\begin{equation}
  \label{Eq1}
  y\in V_{\beta}(j)\Leftrightarrow\exists\pi\,\forall\omega\in\Omega\,[\pi\in\Pi_{\omega}(y,j)\wedge
C_{\pi}\leq\beta].
\end{equation}

For a given $y$, we can read~\eqref{Eq1} in either direction.
\begin{equation}
  \label{Eq2}
  C_{y}^{\ast}(j)=\inf\,\{\beta\geq 0\mid y\in V_{\beta}(j)\},
\end{equation}
\begin{equation}
  \label{Eq3}
  j_{y}^{\ast}(\beta)=\max\,\{j\in\{0,\ldots,20\}\mid y\in V_{\beta}(j)\}.
\end{equation}

When attained, the infimum in~\eqref{Eq2} gives the minimum initial rotation for the required hold.
Equation~\eqref{Eq3} gives the last frame through which the controller can guarantee the close-up within
budget. Empty sets yield $+\infty$ and no feasible frame, respectively. We first fix a branching camera
path and find all initial crop centers that keep both inspections feasible.

\section{Feasible Initial Crop Centers}\label{sec:IV}

\subsection{Image Drift and Coverage}

Consider a material point $p$ on a moving grasper jaw. Fix a branching endoscope path $r$ and all exposure
and submission times. At exposure $i$, we project $p$ from the planned and initial camera poses with the
jaw in its current configuration. The first projection minus the second gives the displacement $d_{ip}$
due to camera motion along image axis $k$.

We normalize horizontal and vertical coordinates by $S_{1}=360$ and $S_{2}=288$ pixels, respectively.
Panning from the lock center $x$ to the current center $c_{i}$ subtracts $c_{i}-x$ from this displacement.
Suppressing the axis index, we bound the residual drift by
\begin{equation}
  \label{Eq4}
  \left\lvert\frac{d_{ip}-c_{i}+x}{a}\right\rvert\leq\varepsilon-\frac{\rho}{S_{k}}.
\end{equation}

Division by $a$ gives drift as a fraction of the display dimension. We set the drift limit
$\varepsilon=0.02$ and reserve $\rho$ display pixels per axis for uncertainty. Over all consistent states
and jaw points, let $d_{i}^{-}$ and $d_{i}^{+}$ denote the minimum and maximum displacement. Let
$K_{i}^{-}$ and $K_{i}^{+}$ denote the extrema of the projected tips and target region over the same
states.

With coverage margin $m_{k}=0.5/S_{k}$ and residual drift allowance $\gamma=a(\varepsilon-\rho/S_{k})$,
the allowed interval $[\ell_{i},u_{i}]$ has endpoints
\begin{equation}
  \label{Eq5}
  \begin{aligned}
    \ell_{i}&=\max\{(a-1)/2,K_{i}^{+}+m_{k}-a/2,x+d_{i}^{+}-\gamma\}, \\
    u_{i}&=\min\{(1-a)/2,K_{i}^{-}-m_{k}+a/2,x+d_{i}^{-}+\gamma\}.
  \end{aligned}
\end{equation}

The terms enforce the source image boundary, a half-pixel coverage margin on each side, and the drift
limit in~\eqref{Eq4}.

\subsection{One Crop per Observation History}

Each node of the display tree represents an observation history at submission. At the root (the lock
frame), we intersect $[\ell_{i},u_{i}]$ with $\{x\}$. A pan from parent $i$ to child $h$ can cover at most
$s_{ih}=v_{k}(t_{h}-t_{i})$. Here $v_{k}$ is the pan rate limit, and $t_{i}$ and $t_{h}$ are the
submission times. The per-axis limits before and after lock are 0.25 and 0.45 per second, respectively.

We use backward reachability~\cite{Ref31,Ref32} followed by forward reconstruction, as in path
parameterization~\cite{Ref33}.

\begin{lemma}[Shared crop sequences]\label{lemma1}
For fixed $x$ and $a$, let $I_{i}$ be the set of centers on one axis that admit a continuation throughout
the subtree at $i$. At a leaf, $I_{i}=[\ell_{i},u_{i}]$. At an internal node,
\begin{equation}
  \label{Eq6}
  I_{i}=[\ell_{i},u_{i}]\cap\,\bigcap_{h\in\operatorname{child}(i)}(I_{h}\oplus[-s_{ih},s_{ih}]).
\end{equation}

Here $\oplus$ denotes Minkowski addition. A causal framing policy exists if and only if both root
intervals are nonempty.
\end{lemma}

\begin{IEEEproof}
To allow every branch, a parent center must lie within one pan step of each child interval. Conversely,
choose any center in the root interval. Equation~\eqref{Eq6} guarantees that each child center can be
chosen in $I_{h}\cap[c_{i}-s_{ih},c_{i}+s_{ih}]$. Repeating this construction gives both continuations
with one crop per shared history. For an empty intersection, we trace the largest lower bound and smallest
upper bound to the conflicting frames and constraints (Supplementary Section~S2).%
\end{IEEEproof}

\subsection{Projection onto the Initial Crop Center}

\begin{figure*}[!t]
\centering
\capstart
\includegraphics{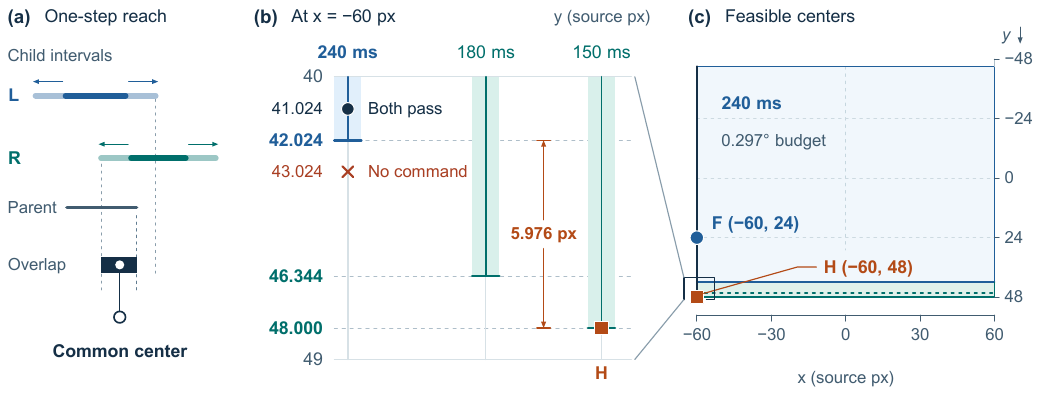}
\caption{Feasible initial crop centers. (a) Expand each child interval by one pan step and intersect both
with the parent interval. (b) Vertical slice through F and H. At the point marked ``Both pass,'' both
branches reached alignment. (c) Feasible region for S000 with 13 viewpoints and a 0.297\textdegree{}
budget. The axes x and y denote horizontal and vertical offsets in source pixels.
Fig.~\ref{FigCurvedNeedle} shows the crop footprints. After release, the width may change every 30~ms
until it locks at $5/6$.}
\label{FigInitialCenters}
\end{figure*}

Fig.~\ref{FigInitialCenters}(a) illustrates one step of~\eqref{Eq6}. Now let the lock center $x$ vary with
the width fraction $a$ fixed. The root equality, \eqref{Eq5}, and the pan limits define a bounded polytope
on each axis. Projecting onto the corresponding component of $x$ yields a closed interval or the empty
set~\cite{Ref34}. The axes decouple, yielding a rectangle $X=X_{1}\times X_{2}$ as in
Fig.~\ref{FigInspectionTiming}(a), with degenerate and empty cases allowed.

Let $P_{r}(j)$ collect the initial centers from which the crop can reach $X$ while holding through frame
$j$. For an admissible width sequence, propagate $X$ backward to $j$ by~\eqref{Eq6} using the preparation
pan limits. At each step, substitute the current width in the boundary and coverage terms of~\eqref{Eq5}.
Intersecting with all earlier frame intervals enforces the common center $y$ throughout the hold and gives
another rectangle.

With adjustable zoom, the width fraction $b_{i}$ at frame $i$ is common to both axes. The feasible set can
therefore be nonrectangular. The points $(1/6,0)$ and $(0,-0.14)$ in Fig.~S2(b) are feasible for $j=8$.
Combining their nonzero coordinates gives $(1/6,-0.14)$. From frame~8 to frame~9, the center can move at
most 0.0075 per axis. The right image boundary requires $b_{9}\leq 0.68167$. Covering the lowest target
point at 0.213 with its half-pixel margin requires $b_{9}\geq 0.69447$.

\begin{proposition}[Shared zoom]\label{proposition1}
Fix $r$, $j$, the frame times, and the lock rectangle $X$. With separate pan limits on each axis and an
independent zoom rate limit, at most eight half-planes describe any nonempty $P_{r}(j)$. For each
direction $n$ below, let $h_{n}$ be the maximum of $n^{\mathrm{T}}y$ over feasible sequences in normalized
coordinates. Then
\begin{equation}
  \label{Eq7}
  \begin{aligned}
    P_{r}(j)&=\{y\mid n^{\mathrm{T}}y\leq h_{n},\forall n\in\mathcal{N}\}, \\
    \mathcal{N}&=\{(\pm 1,0),(0,\pm 1),(\pm 1,\pm 1)\}.
  \end{aligned}
\end{equation}
\end{proposition}

\begin{IEEEproof}
Write $q_{i}=b_{i}/2$ for the crop half-width at preparation frame $i$. Restoring the axis index gives the
boundary and coverage constraints
\begin{equation}
  \label{Eq8}
  \begin{gathered}
    \left\lvert c_{ik}\right\rvert+q_{i}\leq\frac{1}{2}, \\
    K_{ik}^{+}+m_{k}-q_{i}\leq c_{ik}\leq K_{ik}^{-}-m_{k}+q_{i}.
  \end{gathered}
\end{equation}

Over a submission interval $\Delta t$, the pan and zoom rates limit changes in $c_{ik}$ and $q_{i}$ to
$v_{k}\Delta t$ and $w\Delta t/2$. Here $w$ is the maximum width rate (1.15 per second). The hold imposes
$c_{i}=y$ and $b_{i}=b$ for $0\leq i\leq j$. At lock, $c_{20}\in X$ and $b_{20}=a$. Splitting equalities
gives the octagonal form of Miné~\cite{Ref35}. Each row has at most two variables with coefficients $\pm
1$.

Fourier--Motzkin elimination~\cite{Ref36,Ref37} pairs each lower bound on a variable with every upper
bound. These comparisons hold exactly when that variable has an admissible value. Each pair leaves at most
two signed terms. Repeated variables cancel or yield a unary bound after division by two. With only
$y_{1}$ and $y_{2}$ left, the tightest bound in each direction gives~\eqref{Eq7}.%
\end{IEEEproof}

\subsection{From Feasible Centers to Camera Paths}

We compute each $h_{n}$ by linear programming and retain the maximizing centers and widths. For any
requested $y\in P_{r}(j)$, we fix $y$ and solve the same constraints to recover the preparation sequence
and $x$. Lemma~1 supplies both continuations. By~\eqref{Eq4}, adjusting $x$ can improve the minimum drift
margin even on a fixed path.

We take the union of $P_{r}(j)$ over routes with initial rotation $C_{r}\leq\beta$, keeping each region
linked to its common initial motion and both continuations. Taking the convex hull of the four strips in
Fig.~S2(c) would admit the origin, where no route is feasible.

For S000, Fig.~\ref{FigInitialCenters}(b) shows the slice at $360y_{1}=-60$~source pixels. The vertical
coordinate $288y_{2}$ increases downward. For holds of 240, 180, and 150~ms, the lower edge lies at
42.024, 46.344, and 48.000~pixels, respectively. At 240~ms, F lies in the region and~H falls 5.976~pixels
beyond it [Fig.~\ref{FigInitialCenters}(c)]. Shortening the hold to 150~ms brings H onto the boundary. For
a given crop and hold time, which feasible path requires the least initial rotation?

\section{Minimum Initial Rotation and Latest Release}\label{sec:V}

\subsection{Common Stops That Allow Either Inspection}

Command transmission and execution take 120~ms, so the 1480~ms deadline requires authorization by 1360~ms.
Exposure, transfer, and processing take at least 21~ms. Authorization occurs on the first 10~ms tick after
readout and submission. The 1350~ms frame arrives too late. To use the 1320~ms exposure, the endoscope and
receiver wrist must stop by $t_{f}=1260$~ms to settle for 60~ms.

For each straight leg in the yaw--pitch plane, we use quintic time scaling~\cite{Ref38},
$f(u)=10u^{3}-15u^{4}+6u^{5}$ for normalized time $0\leq u\leq 1$. Its first and second derivatives peak
in magnitude at $\alpha=15/8$ and $\kappa=10/\sqrt{3}$. An angular displacement $\varDelta$ is reachable
from rest to rest in $T$ seconds, written $\varDelta\in R(T)$, if and only if
\begin{equation}
  \label{Eq9}
-\frac{v^{-}T}{\alpha}\leq\varDelta\leq\frac{v^{+}T}{\alpha},\quad\lVert\varDelta\rVert_{2}\leq\frac{A_{\max}T^{2}}{\kappa}.
\end{equation}

The componentwise speed limits in yaw and pitch are \mbox{$v^{-}=(12,13)$} and
\mbox{$v^{+}=(14,13)$}~\textdegree{}/s for negative and positive motion, respectively. The acceleration
norm is bounded by \mbox{$A_{\max}=65$}~\textdegree{}/s\textsuperscript{2}. In S000 the 750~ms cue and
20~ms dispatch delay leave at most 490~ms for the second leg. The acceleration bound in~\eqref{Eq9} limits
that leg to 2.703\textdegree{}. The wrist stops at 1250~ms.

Let $E$ contain the distinct viewpoints in an admissible pair $q=(p_{\mathrm{L}},p_{\mathrm{R}})$. For a
second leg starting at tick $s$, the common stop $z$ must lie in
\begin{equation}
  \label{Eq10}
  H_{E,s}=\mathcal{B}\cap(o+R(s-t_{0}))\cap\,\bigcap_{p\in E}(p-R(t_{f}-s)).
\end{equation}

Here $\mathcal{B}$ limits yaw to $\pm$9\textdegree{} and pitch to $\pm$7\textdegree{}, and $t_{0}=140$~ms
is the earliest start. We convert elapsed times to seconds in the reachability calculation. We subtract
$R(t_{f}-s)$ because $p-z$ is the outgoing displacement and yaw speed limits differ by direction. Every
$z$ in~\eqref{Eq10} permits the first leg, a wait if needed, and either continuation. We project $o$ onto
each nonempty intersection over all ticks from dispatch through $t_{f}$. The least distance gives the
kinematic minimum $c_{q}$ over continuous stops. Unreachable pairs have $c_{q}=+\infty$. Our reference
budget is $\beta_{0}=\min_{q}\,c_{q}$.

\subsection{Bounds on Rotation and~Hold Time}

On one axis, let $d$ denote a required point's displacement at inspection and $c$ the final crop center.
The pan limit before lock, the drift bound in~\eqref{Eq4} with $\rho=0$, and the image boundary give
\begin{equation}
  \label{Eq11}
  \begin{aligned}
    y+d&=(y-x)+(d-c+x)+c, \\
    \left\lvert y+d\right\rvert&\leq v_{k}T_{j}+\frac{1-a}{2}+a\varepsilon.
  \end{aligned}
\end{equation}

Here $T_{j}$ is the time between submissions of frame $j$ and the lock frame. At the preparation rate
$v_{k}=0.25$ per second, each extra frame reduces the pan allowance by 0.0075. A violation at any required
point excludes that viewpoint for the jaw under inspection.

For pair $q$, let $O_{q}(j)$ retain the hold constraints and the total pan and zoom available before lock.
We impose~\eqref{Eq5} at~lock and both inspections with a common lock center and the prescribed margin,
relaxing intermediate frame constraints.

\begin{proposition}[Rotation and release]\label{proposition2}
For any finite collection of routes meeting both branches' motion and inspection requirements, the inner
($-$) and outer (+) regions satisfy
\begin{equation}
  \label{Eq12}
  \begin{gathered}
    M_{\beta}^{-}(j)=\bigcup_{r:C_{r}\leq\beta}P_{r}(j), \\
    M_{\beta}^{+}(j)=\bigcup_{q:c_{q}\leq\beta}O_{q}(j), \\
    M_{\beta}^{-}(j)\subseteq V_{\beta}(j)\subseteq M_{\beta}^{+}(j).
  \end{gathered}
\end{equation}

For fixed $y$, let $u_{q}$ and $h_{r}$ be the last hold indices admitting $y$ in $O_{q}(j)$ and
$P_{r}(j)$, respectively. Omitting empty cases gives
\begin{equation}
  \label{Eq13}
  \begin{gathered}
    \min_{q:u_{q}\geq j}\,c_{q}\leq C_{y}^{\ast}(j)\leq\min_{r:h_{r}\geq j}\,C_{r}, \\
    \max_{r:C_{r}\leq\beta}\,h_{r}\leq j_{y}^{\ast}(\beta)\leq\max_{q:c_{q}\leq\beta}\,u_{q}.
  \end{gathered}
\end{equation}
\end{proposition}

\begin{IEEEproof}
Section~\ref{sec:IV} supplies both crop sequences for each point in the inner union. Any feasible policy
uses an admissible pair $q$, meets its endpoint constraints, and costs at least $c_{q}$. This
proves~\eqref{Eq12}. The policy remains feasible for any shorter hold or larger budget. Taking extrema in
the two unions yields~\eqref{Eq13}.%
\end{IEEEproof}

Suppose the budget admits at least one hold. When the infimum in~\eqref{Eq2} is attained,
$C_{y}^{\ast}(j)\leq\beta$ if and only if $j\leq j_{y}^{\ast}(\beta)$. Even with distinct rotation bounds,
a verified path within budget at $j<20$ and exclusion from the outer region at $j+1$ suffice to establish
$j_{y}^{\ast}(\beta)=j$.

\begin{figure*}[!t]
\centering
\capstart
\includegraphics{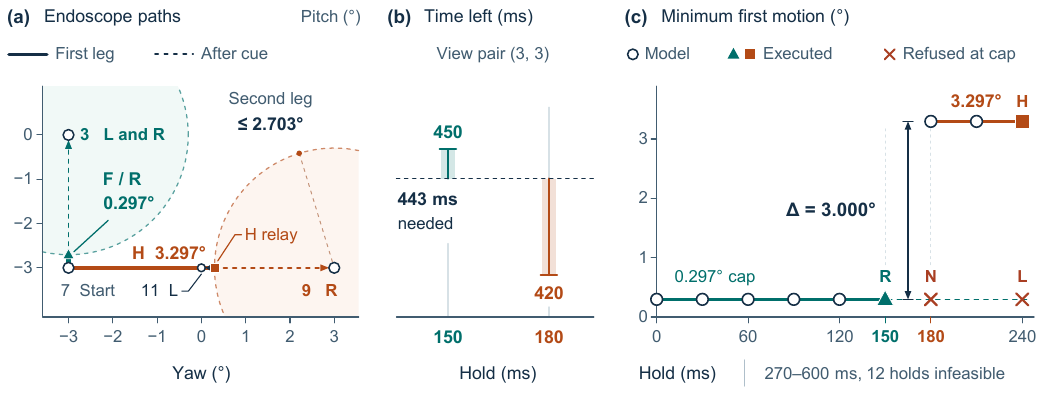}
\caption{Initial rotation for S000. (a) Endpoint labels L and R identify the jaws. Releasing H early
(condition~R) restores the path to viewpoint~3 used by F. With the full hold, the arm moves from the
common stop (H relay) to viewpoint~11 for jaw~L or 9 for jaw~R. Arcs bound second-leg travel at
2.703\textdegree{}. (b) Pair $(3,3)$ needs 443~ms to reframe H. (c) Letters denote test conditions. Open
circles show model minima for H, including the prediction at 180~ms. Filled markers show executions
at~150~ms (R) and 240~ms (H). Crosses mark refusals under $\beta_{0}$ at~180~ms (N) and 240~ms (L).}
\label{FigRotationRelease}
\end{figure*}

In S000, viewpoint~3 serves either jaw [Fig.~\ref{FigRotationRelease}(a)]. The largest downward
displacement there is 12.696~source pixels. The last two terms of~\eqref{Eq11} allow 24 pixels of final
offset and 4.8 of residual drift. Starting 48 pixels below center, H must pan upward by at least
$48+12.696-24-4.8=31.896$~pixels, requiring 443~ms at 72~pixels/s [Fig.~\ref{FigRotationRelease}(b)].

A 240~ms hold leaves 360~ms for panning, enough for 25.92~pixels. This explains the 5.976-pixel gap in
Fig.~\ref{FigInitialCenters}(b). Each extra frame of panning adds 2.16~pixels. Two still leave a
1.656-pixel deficit. Releasing H 90~ms earlier, at~150~ms, allows 450~ms. Holding for 180~ms leaves
420~ms, 23~ms too little for pair $(3,3)$.

At 150~ms, 13~viewpoint pairs pass the motion and endpoint tests. Only $(3,3)$ attains $\beta_{0}$. At
180~ms both surviving pairs, $(9,9)$ and $(11,9)$, require viewpoint~9 for the right jaw. Viewpoints 3 and
9 lie 3\textdegree{} and 6\textdegree{} from viewpoint~7. By the triangle inequality, subtracting the
2.703\textdegree{} second-leg limit gives lower bounds of 0.297\textdegree{} and 3.297\textdegree{}. The
paths in Fig.~\ref{FigRotationRelease}(a) attain both bounds with feasible crops. The 240~ms route for~H
also covers 180 and 210~ms. Extending the hold from 150 to 180~ms thus changes the right jaw's inspection
viewpoint and adds 3\textdegree{}. Under $\beta_{0}$, frame~5 is the latest release
[Fig.~\ref{FigRotationRelease}(c)].

The horizontal pan limit rules out all 12~holds from 270 to 600~ms at any budget. To fit the locked width,
H must move right from $-$60 to at least $-$30~source pixels. The 330~ms remaining at 270~ms allow just
29.7~pixels.

\begin{corollary}[When endpoint constraints suffice]\label{corollary1}
Fix $j$. If each nonempty $O_{q}(j)$ lies in some $P_{r}(j)$ with $C_{r}\leq c_{q}$, all three regions
in~\eqref{Eq12} coincide for every budget. Indeed, every point in the outer union then has a
complete~route within~budget.\hspace*{\fill}\nobreakspace\IEEEQED
\end{corollary}

\subsection{Value of Knowing the Initial Crop}

Could the arm use the same initial motion for~F and~H and compensate after the cue? We fix the hold time
and let each crop have its own display sequence and pair of final viewpoints. We apply~\eqref{Eq10} to
every combination of two admissible pairs, covering up to four endpoints, and verify the full routes for
both crops with a shared first leg.

Let $C_{\mathrm{F}}$ and $C_{\mathrm{H}}$ denote the individual minima and $C_{0}$ the minimum initial
rotation with a shared first leg. For finite minima and equally weighted crops, choosing the motion for
the displayed crop saves
\begin{equation}
  \label{Eq14}
C_{0}-\frac{C_{\mathrm{F}}+C_{\mathrm{H}}}{2}=[C_{0}-\max(C_{\mathrm{F}},C_{\mathrm{H}})]+\frac{\left\lvert
C_{\mathrm{F}}-C_{\mathrm{H}}\right\rvert}{2}.
\end{equation}

The first term measures the extra rotation beyond the larger minimum. The second is half the gap between
minima. In S000 at~240~ms, the shared first leg costs 3.297\textdegree{}, exactly what H requires.
Choosing the motion for the displayed crop saves 3\textdegree{} on F and 1.5\textdegree{} on average. We
count infeasible shared motions separately.

\subsection{From Path Selection to Correction}

The controller in Algorithm~\ref{AlgControl} (J2) returns a verified route for $y\in M_{\beta}^{-}(j)$ and
rules out the request for $y\notin M_{\beta}^{+}(j)$. Requests between these regions remain unresolved. We
record timeouts separately. Shortening the hold requires approval. During execution the controller submits
a crop for each frame and checks whether one quantized command can correct every offset consistent with
the final reading.

\begin{figure}[!t]
\centering
\begin{minipage}{88mm}
\footnotesize
\refstepcounter{algorithm}\label{AlgControl}
\renewcommand{\arraystretch}{1.12}
\setlength{\tabcolsep}{2pt}
\begin{tabular}{R{6mm}L{82mm}}
\hline
\multicolumn{2}{l}{\textbf{Algorithm~\thealgorithm}\enspace Endoscope Motion and Crop Control} \\
\hline
1 & \textbf{Offline}\enspace{}Precompute admissible pairs, bounds, and paths. \\
2 & \textbf{Online}\enspace{}Read submitted crop history, timing, and $j$ or $\beta$. \\
3 & \textbf{If} the frame is stale or the initial crop invalid, stop. \\
4 & Screen pairs using $c_{q}$ and $O_{q}(j)$. Retain ties. \\
5 & Reconstruct and verify routes that can affect the choice. \\
6 & \textbf{If} time expires, report a timeout and stop. \\
7 & Report bounds, status, and the best verified path, if any. \\
8 & \textbf{If} the path shortens the hold, seek approval and stop. \\
9 & \textbf{If} no path meets the request, withhold motion and stop. \\
10 & Submit crops. At lock, schedule the first leg to $z$ for $t_{0}$. \\
11 & On cue, dispatch the wrist and select the continuation. \\
12 & After dispatch and arrival at $z$, start the second leg. \\
13 & Once both settle, inspect the latest full RGB frame. \\
14 & After readout and submission, seek a common command. \\
15 & Authorize once if valid and timely. Otherwise hold. \\
16 & \textbf{If} issued, verify alignment at closure and for 200~ms. \\
\hline
\end{tabular}
\end{minipage}
\end{figure}

For a fixed root and widths, \eqref{Eq6} and reconstruction take linear time in the number of nodes.
Computing~\eqref{Eq7} requires at most eight directional optimizations per route and hold time. Total cost
depends on the number of pairs, split times, and paths examined and the size of each optimization. We
verify the results offline by independent linear programming~\cite{Ref39,Ref40} (Supplementary
Section~S3).

We test the predicted release frame in closed loop by requiring timely alignment for either jaw. We then
check independently whether holding the crop one frame longer excludes every path within budget.

\section{Closed-Loop Experiments}\label{sec:VI}

\begin{table*}[!t]
\caption{Selection and Verification of Crop Pairs by Handoff Task}
\label{TabSelection}
\centering
\begin{minipage}{178mm}
\footnotesize
\centering
\setlength{\tabcolsep}{3pt}
\renewcommand{\arraystretch}{1.21}
\begin{tabular}{L{34mm}C{14mm}C{19mm}C{20mm}C{19mm}C{35mm}C{37mm}}
\hline
\multirow{2}{*}{\textbf{Task}} & \multicolumn{4}{c}{\textbf{13 viewpoints}} & \multicolumn{2}{c}{\textbf{45 viewpoints, selected pairs}} \\
\cline{2-5}\cline{6-7}
 & \textbf{All} & \textbf{Timing} & \textbf{Selected} & \textbf{Verified} & \textbf{Over original cap} & \textbf{Switch at new cap} \\
\hline
P\enspace{}Ring & 16 & 15 & 3 & 3 & 2/3 & 2/3 \\
W\enspace{}Straight needle & 16 & 13 & 2 & 2 & 1/2 & 1/2 \\
B\enspace{}Ball cluster & 16 & 14 & 2 & 2 & 0/2 & 0/2 \\
S\enspace{}Curved needle & 16 & 16 & 10 & 10 & 4/10 & 1/10 \\
\hline
\textbf{All tasks} & \textbf{64} & \textbf{58} & \textbf{17} & \textbf{17} & \textbf{7/17} & \textbf{4/17} \\
\hline
\end{tabular}%
\par\smallskip
\begin{minipage}{\linewidth}
\footnotesize\noindent Timing counts assemblies in which initial motion allowed a later cue. We selected
at most one pair per assembly. A verified switch required more rotation for the harder crop, completion on
both branches at the predicted release, and exclusion one frame later at the original budget. The last two
columns use the 13-view and recomputed 45-view budgets, respectively, with selected pairs as the
denominator.
\end{minipage}
\end{minipage}
\end{table*}

\subsection{Selecting Matched Close-Ups}

For each of 64 simulated assemblies (16 per task), we compared the latest admissible cue times with and
without anticipatory motion. We tested native occlusion, two added occluder configurations, and full
occlusion. Anticipatory motion allowed a later cue in 129 of 500 combinations of initial viewpoint and
occlusion. In these settings, spanning 58 assemblies, we used the latest kinematically admissible cue.

\begin{figure*}[!t]
\centering
\capstart
\includegraphics{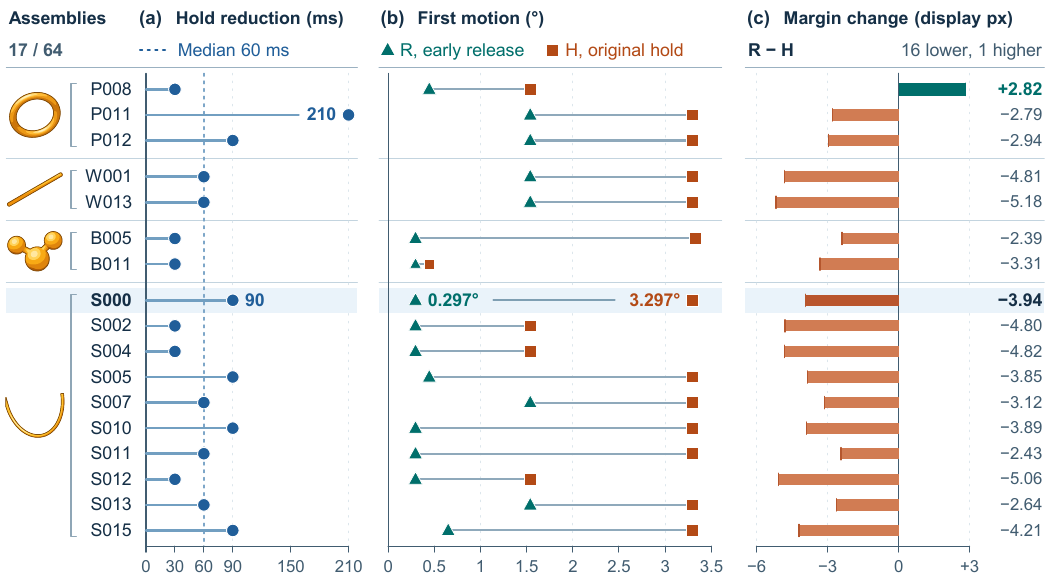}
\caption{Earlier release of the harder crop in 17 of 64 assemblies. (a) Minimum hold reduction in 30~ms
steps. (b) First-leg angles averaged over both jaw choices. Both branches completed with the original (H)
and shortened (R) holds. The controller withheld correction in L and N. (c) Change in minimum drift margin
(R $-$ H) over both branches, axes, and frames from lock onward. Negative values indicate less margin
after early release.}
\label{FigReleaseEffects}
\end{figure*}

We sampled initial crop centers on a $5\times 5$ grid spaced at $1/12$ of each image dimension. The hold
extended through $j_{0}=15$ (450~ms) for the inner nine centers and $j_{0}=8$ (240~ms) on the perimeter.
We paired centers with the same hold, $a=5/6$, and $\rho=0$. The lower bound in~\eqref{Eq13} had to equal
$\beta_{0}$ for the easier crop and be finite but strictly higher for the harder crop. At $\beta_{0}$, the
upper bound $U$ on the harder crop's last feasible frame had to satisfy $0\leq U<j_{0}$. Before execution,
we chose the nearest eligible pair per setting and retained the first qualifying setting per assembly in a
prespecified order (Table~S5).

Six assemblies offered no timing advantage. Of the other 58, 41 lacked a qualifying pair. The harder crop
required more rotation in all 17 selected pairs. Releasing it at $U$ restored feasibility at $\beta_{0}$
(Table~\ref{TabSelection}). We observed this switch in 17 of 64 assemblies (26.56\%). Resampling whole
assemblies within tasks 10,000 times gave a descriptive 95\% bootstrap interval~\cite{Ref41} of
17.19\%--35.94\%. All 17 switches occurred with added occlusion and a 750~ms cue, including 7 among the 48
assemblies outside the curved-needle task.

\subsection{Testing the Predicted Crop Boundary}

At $\beta_{0}$ we tested the last feasible boundary along the segment from the easier to the harder crop
center. In S000 at 240~ms, a center one source pixel inside the boundary (vertical coordinate
41.024~pixels) allowed both branches to complete [Fig.~\ref{FigInitialCenters}(b)]. One pixel outside, at
43.024~pixels, the endpoint bound excluded every route within budget. Both branches completed at all 17
inside points. Independent bounds excluded all 17 outside points, and the controller withheld correction
for either jaw. The computed inner and outer boundaries differed by at most 0.0082 source pixels
(Table~S3).

We varied the lock center while fixing the path, full-frame images, exposure times, and crop widths. From
lock onward, we subtracted observed drift from the limit in~\eqref{Eq4} and took the minimum margin over
both crops, jaws, axes, and frames. Replanning after lock left all 17 minima unchanged. Allowing the lock
center $x$ to move improved 16 of them, raising the median from nearly zero to 4.738 display pixels.

\subsection{Recovery of the Original Endoscope Path}

In S000, J2 (Algorithm~\ref{AlgControl}) reached viewpoint~3 for either jaw with the easier crop at
$\beta_{0}$ (F). With the harder crop and the same 240~ms hold, lifting the cap allowed J2 to reach
viewpoint~11 or 9 (H). Reinstating the cap ruled out that hold (L). Releasing at 150~ms (R) restored the
path to viewpoint~3. At 180~ms (N), no path fit the budget [Fig.~\ref{FigRotationRelease}(c)].

\begin{table*}[!t]
\caption{Paired Reductions in Executed Endoscope Rotation}
\label{TabMotion}
\centering
\begin{minipage}{178mm}
\footnotesize
\centering
\setlength{\tabcolsep}{3pt}
\renewcommand{\arraystretch}{1.2}
\begin{tabular}{L{26mm}C{10mm}L{17mm}C{19mm}C{21mm}C{24mm}L{61mm}}
\hline
\textbf{Comparison} & $n$ & \textbf{Motion} & \textbf{Mean (\textdegree{})} & \textbf{Median (\textdegree{})} & \HeadCell{\textbf{Equal-task} \\ \textbf{mean (\textdegree{})}} & \textbf{Matched conditions} \\
\hline
A. Same hold & \multirow{2}{*}{16} & Initial & \textbf{0.938} & 0.879 & 0.702 & Both crops at the original hold \\
U2 $-$ J2 &  & Total & 0.774 & 0.806 & 0.574 & Matched exposure and area \\
\hline
B. Same crop & \multirow{2}{*}{17} & Initial & \textbf{1.944} & 1.757 & 1.765 & Harder crop held 30--210~ms less \\
H $-$ R &  & Total & 1.695 & 1.648 & 1.617 & Median reduction of 60~ms \\
\hline
\end{tabular}%
\par\smallskip
\begin{minipage}{\linewidth}
\footnotesize\noindent $n$ counts assemblies. We averaged differences over jaws and, in A, both crops. The
mean and median weight assemblies equally. The equal-task mean averages the four task means (Table~S6).
Positive values indicate less rotation with a crop-specific first leg (J2) in A or earlier release (R) in
B. Fig.~\ref{FigReleaseEffects}(c) uses R $-$ H for the drift margin.
\end{minipage}
\end{minipage}
\end{table*}

Both branches completed in~F, H, and~R in all 17 assemblies. At $\beta_{0}$, independent bounds excluded
the original hold (L) and frame $U+1$ (N) for the harder crop. We matched runs by assembly and jaw to
check for path recovery. F and H followed different paths in all 34 comparisons. The matched runs for F
and R had identical yaw, pitch, and full-frame images at all 69 exposures. The displayed sequences
differed in every comparison, yet the correction commands and their effect times matched throughout
(Supplementary Section~S4).

Every first leg ended at least 60~ms before the cue. In S000, shortening the hold by 90~ms saved
3\textdegree{} and reduced the minimum drift margin by 3.94 display pixels (Fig.~\ref{FigReleaseEffects}).
The required hold reduction ranged from 30 to 210~ms, with a median of 60~ms. The margin fell in 16
assemblies and rose by 2.82 display pixels in P008.

Earlier release saved an average of 1.944\textdegree{} in initial rotation and 1.695\textdegree{} in total
travel (Table~\ref{TabMotion}-B). The crop traveled 5.856 source pixels farther before lock and the
minimum drift margin fell by 3.375 display pixels on average.

\begin{table*}[!t]
\caption{Crop Control, Route Selection, and Planning Time}
\label{TabControls}
\centering
\begin{minipage}{178mm}
\footnotesize
\centering
\setlength{\tabcolsep}{3pt}
\renewcommand{\arraystretch}{1.24}
\begin{tabular}{L{20mm}C{24mm}C{28mm}C{23mm}C{23mm}L{60mm}}
\hline
\multicolumn{6}{l}{\textbf{A. Crop control on the same endoscope path}} \\
\textbf{Rule} & \textbf{Improved} & \HeadCell{\textbf{Median margin} \\ \textbf{(display px)}} & \HeadCell{\textbf{$\Delta$ pre} \\ \textbf{(source px)}} & \HeadCell{\textbf{$\Delta$ post} \\ \textbf{(source px)}} & \textbf{Crop centers that may change} \\
\hline
J0 & --- & $1.1\times 10^{-5}$ & --- & --- & Reference sequence \\
Suffix & 0/17 & $1.1\times 10^{-5}$ & 0 & 0 & After lock \\
G & 16/17 & 4.738 & +1.008 & +1.124 & From release, including lock \\
\hline
\end{tabular}%
\par\nointerlineskip
\begin{tabular}{L{20mm}C{19mm}C{19mm}C{19mm}L{101mm}}
\multicolumn{5}{l}{\textbf{B. Assemblies completing both branches}} \\
\textbf{Rule} & \textbf{F} & \textbf{H} & \textbf{R} & \textbf{Available motion and selection rule} \\
\hline
Wait & 0/17 & 0/17 & 0/17 & Wait for the cue before moving. \\
M2 & 17/17 & 0/17 & 17/17 & Choose any route at the kinematic minimum. \\
P2 & 17/17 & 17/17 & 17/17 & Rank ties by point displacement and check full geometry. \\
J2 & 17/17 & 17/17 & 17/17 & Select a route under the full constraints of Algorithm~\ref{AlgControl}. \\
\hline
\end{tabular}%
\par\nointerlineskip
\begin{tabular}{L{38mm}L{57mm}L{83mm}}
\multicolumn{3}{l}{\textbf{C. Independent computation and control conditions}} \\
\textbf{Check} & \textbf{Result} & \textbf{Basis of comparison} \\
\hline
Offline linear program & 51/51 decisions matched & Same candidates, full constraints at every frame \\
Online linear program & 102/102 calls timed out & One call per jaw per decision, 60~ms limit \\
J2 planning & 2.898~ms median, 8.145~ms at P95 & 158 distinct calls after precomputation \\
Native occlusion & 63/64, 64/64, 64/64 & Fixed, Wait, and~J2, respectively, both branches \\
Full occlusion & 0/64 for each controller & All three controllers withheld correction \\
\hline
\end{tabular}%
\par\smallskip
\begin{minipage}{\linewidth}
\footnotesize\noindent A compares identical paths, full frames, exposure times, and widths. Improvement
means a gain above $10^{-5}$ display pixels over J0. Dashes mark the reference. $\Delta$ pre and $\Delta$
post give mean changes in pan travel relative to J0 before and after lock. B compares the original holds
(F, H) and early release (R). Independent bounds excluded H at the M2 budget. Fixed keeps the camera
stationary. P95 denotes the 95th percentile.
\end{minipage}
\end{minipage}
\end{table*}

At the original hold time, U2 shared a first leg across crops and J2 chose one for the displayed crop.
Both allowed separate continuations for each crop and jaw, with no extra angular cap. All eight runs (two
controllers $\times$ two crops $\times$ two jaws) completed in 16 assemblies. In each, the shared minimum
equaled the larger individual minimum. By~\eqref{Eq14}, the entire 0.938\textdegree{} mean saving came
from the easier crop (Table~\ref{TabMotion}-A).

B005 required different first legs. Each crop admitted a path on its own. All 42 combinations of viewpoint
pairs contained two endpoints too far apart to reach from a common stop [Fig.~S3(a) and (b)].

\subsection{Route Choice and Planning Time}

The reference rule (J0) chose the feasible lock center nearest the initial center. Suffix retained that
center and replanned subsequent crops. G also optimized the lock center to increase the drift margin
(Table~\ref{TabControls}-A). On average, G panned 1.008 source pixels farther than J0 before lock and
1.124 farther afterward.

Waiting for the cue (Wait) yielded no completions in~F, H, or~R. M2 could use any route at the kinematic
minimum. It completed F and~R in all 17 assemblies. H exceeded that budget in all 17. P2 used a single
point's displacement to break ties while retaining full geometric checks and route selection.

In six assemblies, L and N coincided because releasing one frame earlier sufficed. Counting each call once
left 158 of 170 combinations (five conditions $\times$ two jaws $\times$ 17 assemblies). P2 and J2 agreed
on motion, display, and outcome throughout. P2 was faster in 25 calls.

\begin{figure*}[!t]
\centering
\capstart
\includegraphics{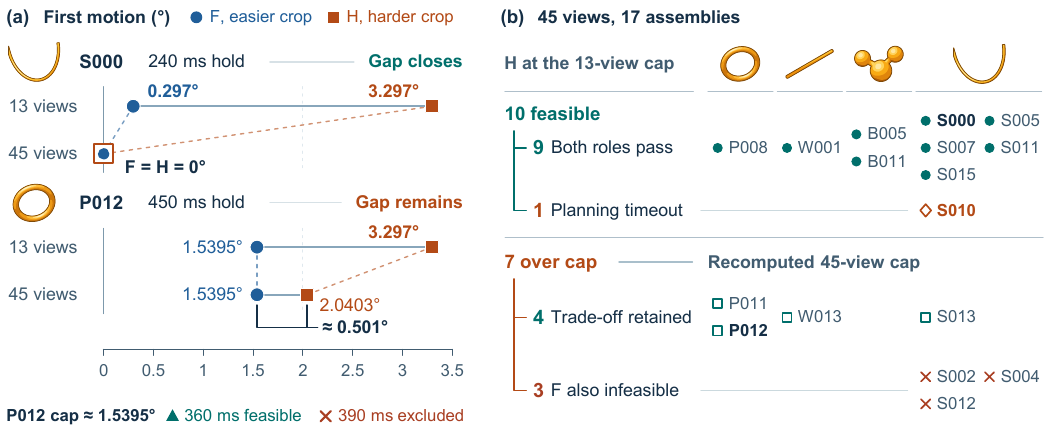}
\caption{Additional inspection viewpoints for the same 17 of 64 assemblies identified in
Fig.~\ref{FigReleaseEffects}. (a) Solid lines join the measured initial rotations for the easier (F) and
harder (H) crops at a common hold time. Dashed lines follow each crop across viewpoint sets. (b) We first
tested H against the original 13-view budget. ``Both roles pass'' denotes completion for both cue
outcomes. For the seven assemblies still over budget, we recomputed the kinematic minimum with 45
viewpoints.}
\label{FigAdditionalViews}
\vspace*{-3pt}
\end{figure*}

An offline linear program enforcing all frame constraints on the same candidate paths matched J2 on all 51
decisions (F, H, and R in 17 assemblies). All 102 online calls to this solver exceeded the 60~ms limit. J2
planning took a median of 2.898~ms after precomputation (95th percentile, 8.145~ms).

Of 7,497 queries for minimum rotation, 3,797 yielded paths attaining the lower bound and 3,700 were
infeasible. Both bounds agreed on all 1,950 queries for the latest release. We checked 549 breakpoints
independently by linear programming (Table~S4).

\subsection{Viewpoint Availability and Execution Conditions}

With a 600~ms cue, a 150~ms hold, and no added occluder, Wait and~J2 each completed both branches in all
64 assemblies. A stationary endoscope (Fixed) sufficed in 63. Under full occlusion all three controllers
withheld correction.

Increasing the number of viewpoints from 13 to 45 eliminated the 3\textdegree{} difference in
Fig.~\ref{FigCurvedNeedle} [Fig.~\ref{FigAdditionalViews}(a)]. With the full 240~ms hold in S000, the arm
waited for the cue and then rotated 1.5\textdegree{} to viewpoint~22 for~F or 24 for~H. In P012 at 450~ms,
H still required 0.501\textdegree{} more than F. The original 1.5395\textdegree{} budget allowed 360~ms
but excluded 390~ms.

At the original budget, ten assemblies admitted a path for~H with 45 viewpoints
[Fig.~\ref{FigAdditionalViews}(b)]. Both branches completed in nine assemblies. In S010, planning timed
out for the right jaw. Of the seven still over budget, four retained the switch at the recomputed
kinematic minimum (Table~\ref{TabSelection}). In the other three the new minimum was zero and even F
required initial motion. With 13 viewpoints, advancing the cue by 30~ms removed the need for early release
in B005 and B011.

We tested 342 requests across 16 assemblies under modeled disturbances (Table~S9). Nominal used planned
timing and geometry. TimeOnly allowed for timing uncertainty. FixedReserve used one set of margins for all
modeled disturbances. Adaptive used timing and projection bounds specific to the disturbance class.
TimeOnly completed both branches in 224 requests, with projections within bounds in 136. All 223 requests
completed by Adaptive stayed within its predicted bounds. With a separate, persistent calibration bias of
half a source pixel, Nominal and TimeOnly each authorized corrections in error on the same two inputs.
FixedReserve and Adaptive received an explicit warning that calibration was out of range and withheld
correction.

In these trials, the controller inherited the crop at handoff. With advance notice of the next task, when
must the preceding controller start to reframe?

\section{Choosing the Close-Up Before Handoff}\label{sec:VII}

\subsection{Framing With Advance Notice}

\begin{figure*}[!t]
\centering
\capstart
\includegraphics{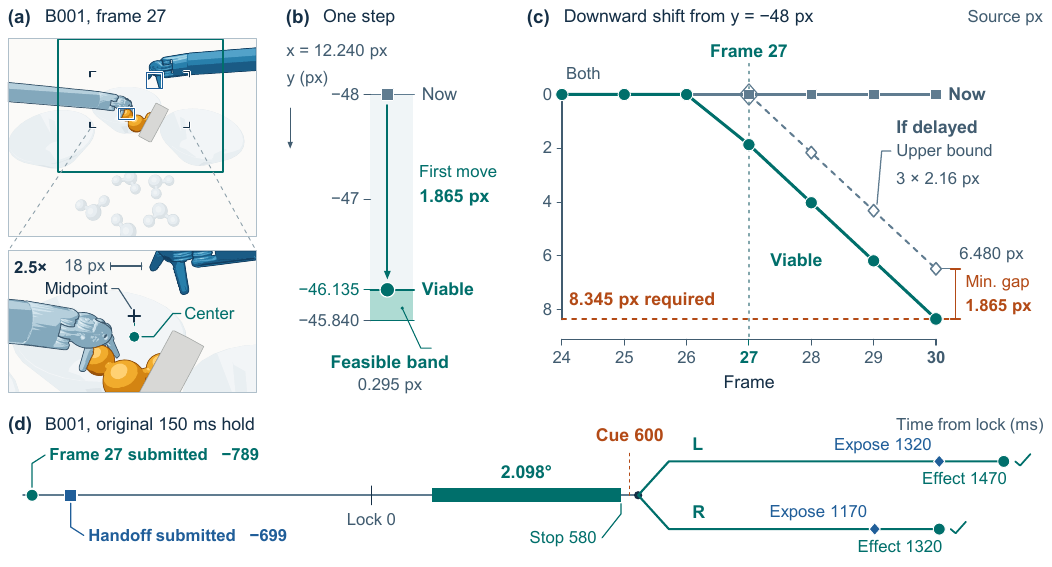}
\caption{Preserving the 150~ms hold in B001. (a) The 2.5$\times$ inset marks the tip midpoint (cross) and
crop center (dot labeled Center). (b) The axes give offsets from the image center in source pixels.
\textit{Viable} moved down 1.865 source pixels at frame~27. (c) Solid lines trace independent runs. The
dashed line bounds the remaining travel at 6.480~pixels if panning starts at frame~28. Both vertical axes
increase downward. (d) The first two events are crop submissions. L and R denote the inspection branches.
Corrections took effect 1470 and 1320~ms after lock.}
\label{FigHandoffTiming}
\end{figure*}

As the receiver approached, a controller tracked both instrument tips~\cite{Ref25,Ref42}. At handoff, J2
inherited the crop submitted for frame~30 of the preceding stage. The shared exposure at $-$720~ms
preceded preparation frame~0 at $-$600~ms. We tested six rules in 128 environments, one with native and
one with added occlusion for each of the 64 assemblies. Each environment required a hold of 150 or 240~ms
with no extra cap on initial rotation.

On the $5\times 5$ grid, \textit{Near} favored neighboring points closest to the previous target and
\textit{Center} those nearest the image center. \textit{Mid} favored eligible neighbors closest to the
midpoint between the two tip-box centers. \textit{Now} tracked that midpoint over continuous crop
positions.

\textit{Outer} and \textit{Viable} used the same objective with advance notice of the hold, cue time, and
correction deadline for either jaw. Using the 13 calibrated viewpoints, we computed the unions
in~\eqref{Eq12}. Let $M$ denote the union of endpoint regions $O_{q}$ for \textit{Outer} or of full path
regions $P_{r}$ for \textit{Viable}. To reach $M$ by the scheduled handoff submission $t_{h}$, the crop
center $c_{i}$ at frame $i$ must satisfy
\begin{equation}
  \label{Eq15}
  c_{i}\in M\oplus[-\delta_{i},\delta_{i}]^{2},\quad\delta_{i}=v\,\max(0,t_{h}-\overline{t}_{i}).
\end{equation}

The quantity $\delta_{i}$ bounds how far the crop can pan on each axis before handoff. Here
$\overline{t}_{i}$ is the earliest submission time for frame $i$ and $v=0.25$ per second on each
normalized axis. We applied~\eqref{Eq15} to centers reachable in one step under current coverage and image
bounds. Later tip positions could narrow this set.

The cue identified the jaw during execution. We ran each outcome separately and required both runs to meet
the framing, inspection, and correction criteria. Joint completion also required the same crop at handoff
and identical displays and motion until the cue.

\subsection{When the Crop Must Move}

At frame~27 in ball-cluster assembly B001, the midpoint lay 58.24 source pixels above the image center
[Fig.~\ref{FigHandoffTiming}(a)]. \textit{Now} kept the crop as high as possible, with its center at
$-$48~pixels. The next inspection required a downward pan. At the midpoint's horizontal coordinate of
12.240~pixels, \eqref{Eq15} restricted the 2.16-pixel range to a band 0.295~pixels wide
[Fig.~\ref{FigHandoffTiming}(b)].

Holding the center at $-$48 pixels for one more frame would leave three updates (frames 28--30). These
would allow at most $3\times 2.16=6.480$ source pixels of downward travel. The endpoint constraints
required at least 8.344837 pixels, leaving a shortfall of 1.864837 pixels
[Fig.~\ref{FigHandoffTiming}(c)]. \textit{Viable} moved down 1.864903~pixels at frame~27 and used the full
allowance on each remaining step.

\textit{Viable} submitted frame~27 at $-$789~ms and the handoff crop at $-$699~ms
[Fig.~\ref{FigHandoffTiming}(d)]. The endoscope completed its 2.098\textdegree{} rotation at 580~ms,
before the cue at 600~ms. Corrections took effect at 1470~ms on the left branch and 1320~ms on the right.
Both runs maintained alignment for 200~ms. In S000, shortening the hold restored the original camera path.
In B001, panning before handoff preserved the full 150~ms hold.

\begin{table*}[!t]
\caption{Joint Completion and Framing Performance Across 128 Environments}
\label{TabFraming}
\centering
\begin{minipage}{178mm}
\footnotesize
\centering
\setlength{\tabcolsep}{3pt}
\renewcommand{\arraystretch}{1.13}
\begin{tabular}{L{22mm}C{20mm}C{28mm}C{19mm}C{29mm}C{30mm}C{30mm}}
\hline
\multirow{2.45}{*}{\textbf{Rule}} & \multicolumn{3}{c}{\textbf{Joint completion}} & \multicolumn{3}{c}{\textbf{Preceding task}} \\
\cline{2-4}\cline{5-7}
 & \HeadCell{\textbf{Native} \\ \textbf{(of 64)}} & \HeadCell{\textbf{Added occlusion} \\ \textbf{(of 64)}} & \HeadCell{\textbf{All} \\ \textbf{(of 128)}} & \HeadCell{\textbf{Qualified time} \\ \textbf{(ms)}} & \HeadCell{\textbf{Midpoint error} \\ \textbf{(display px)}} & \HeadCell{\textbf{Window travel} \\ \textbf{(source px)}} \\
\hline
Near & 64 & 31 & 95 & 592.5 & 53.14 & 5.34 \\
Center & 64 & 31 & 95 & 592.5 & 56.79 & 4.55 \\
Mid & 64 & 28 & 92 & 600.0 & 18.87 & 55.89 \\
Now & 63 & 28 & 91 & 600.0 & 9.33 & 49.70 \\
Outer & 64 & 31 & 95 & 600.0 & 9.36 & 49.93 \\
Viable & 64 & 31 & 95 & 600.0 & 9.36 & 49.93 \\
\hline
\end{tabular}%
\par\smallskip
\begin{minipage}{\linewidth}
\footnotesize\noindent A 1.5$\times$ view qualified if it was at most 150~ms old and covered at least 90\%
of each tip box. Handoff required full coverage with a margin of 0.5 source pixels. Midpoint error is the
time-weighted distance from the crop center to the tip midpoint during qualifying intervals. Window travel
is the crop center's path length. We averaged both across branches and took the shorter qualifying
duration. The last three columns report means over 128 environments.
\end{minipage}
\end{minipage}
\end{table*}

\textit{Viable} met the joint criterion in 95 of 128 environments, including all 91 in which \textit{Now}
succeeded (Table~\ref{TabFraming}). Initial rotations matched in those 91 environments. The paired gain
was 3.125 percentage points (descriptive 95\% interval, +0.781 to +6.250 points, from 10,000 bootstrap
resamples of assemblies within tasks). Of the 33 environments where both rules failed, 22 lacked an
admissible viewpoint pair and 11 required more motion than time allowed.

All four gains arose in the ball-cluster task (Table~S7). With added occlusion in B001, B005, and B013,
the crops from \textit{Now} and \textit{Mid} allowed at most a 30~ms hold at any angular budget.
\textit{Viable} preserved the assigned holds of 150, 240, and 150~ms, respectively. B013 required panning
by frame~27, yet the arm could wait for the cue.

In B011 under native occlusion, the two runs of \textit{Now} delivered the same final crop. Differences in
submission times changed seven earlier displayed frames. Under the stricter criterion of identical
submission times across branches, \textit{Viable} gained four completions and lost one relative to
\textit{Now} (+2.344 percentage points, 95\% interval $-$0.781 to +5.469).

\subsection{When Simpler Framing Rules Suffice}

\textit{Near}, \textit{Center}, and \textit{Outer} succeeded in the same 95 environments as
\textit{Viable}. We compared midpoint errors only over intervals in which both rules qualified. Relative
to \textit{Now}, \textit{Viable} increased mean midpoint error by 0.034 display pixels and window travel
by 0.227 source pixels. Compared with \textit{Center}, it kept the crop 47.40 display pixels closer to the
midpoint while panning 45.38 source pixels farther. In the three recoveries under added occlusion,
\textit{Viable} preserved 600~ms of uninterrupted close-up before handoff. Its subsequent drift margin was
nearly zero. \textit{Center} retained 4.28--5.41 display pixels.

\textit{Outer} and \textit{Viable} produced the same displays, endoscope paths, commands, feedback, and
outcomes in all 128 environments. Submission times during framing matched in 127.
Corollary~\ref{corollary1} explains why both rules admitted the same handoff centers. For each of 8,115
nonempty endpoint regions $O_{q}$, we found a route satisfying $O_{q}\subseteq P_{r}$ and $C_{r}\leq
c_{q}$ within numerical tolerance. In 7,972 cases the route could also retain the original viewpoint pair.
For these holds, \textit{Outer} could use endpoint constraints for framing and leave path construction to
J2.

We computed the longest hold for each submitted crop in the 95 environments with a kinematic budget
$\beta_{0}$. \textit{Center} allowed a longer hold than \textit{Viable} in 51 environments and the same
hold in 44. In separate runs at each rule's predicted limit, \textit{Mid} met the joint criterion in all
95 environments and \textit{Viable} in 94 (Table~S8). In B001, a 6.2~ms submission delay on the left
branch changed the next 12 displayed frames (Fig.~S4). Both branches held the same crop for 150~ms, but
their earlier displays differed. In the original trial (Fig.~\ref{FigHandoffTiming}), the displays matched
through handoff.

\section{Discussion and Conclusion}\label{sec:VIII}

The crop already on display is part of the motion planner's state. Both crops in
Fig.~\ref{FigCurvedNeedle} keep the tips visible and leave the same time to pan before lock. To
accommodate the downward shift of the jaw image at viewpoint~3, the lower crop would have to pan upward
faster than allowed [Fig.~\ref{FigRotationRelease}(b)]. This constraint links instrument
tracking~\cite{Ref1,Ref43,Ref44} to planning a common approach to several targets~\cite{Ref4}. One crop
sequence must serve both branches until the cue. Adding viewpoints in S000 gave each crop a feasible path
that could start after the cue [Fig.~\ref{FigAdditionalViews}(a)]. In P012, the harder crop still required
more initial rotation.

Can the arm wait for the cue and move afterward if needed? Every assembly allowed this with a 150~ms hold,
a 600~ms cue, and no added occlusion (Section~\ref{sec:VI}-E). With the original viewpoints in S000,
holding the lower crop for 240~ms required more initial rotation. If the task permits a shorter hold, the
planner can propose the latest feasible release for approval. Earlier release restored the path to
viewpoint~3 by allowing more time to pan while keeping the arm's earliest start fixed. In B001, the crop
chosen by \textit{Now} allowed at most a 30~ms hold even without an angular cap. Advance notice of the
hold, cue time, and deadline let the preceding controller pan before handoff and preserve the full 150~ms
(Fig.~\ref{FigHandoffTiming}). Where Corollary~1 applies, endpoint constraints suffice to choose the
handoff crop. Recentering can provide more drift margin or a longer hold at the cost of greater midpoint
error.

In B013, the arm could wait for the cue, yet panning had to begin before handoff. Delaying the downward
pan by one frame would have left the crop at least 0.553~source~pixels short of the handoff region
(Table~S7). To test whether hardware can resolve that gap, we would measure projection errors at
corresponding jaw points~\cite{Ref45} and the delay from exposure to the visible display
update~\cite{Ref46}. Arm start and stop times, together with the delay from command to physical
correction~\cite{Ref47}, determine the time available for inspection. Persistent calibration bias led to
erroneous authorizations in simulation, so the jaw offsets inferred after settling also need an
independent check. A change in the available viewpoints, cue timing, error allowances, or the requirement
to complete the first leg calls for new bounds.

For each branching path, backward propagation identifies the initial crop centers that allow a shared
display sequence until the cue and either jaw inspection thereafter. Matching bounds give the minimum
initial rotation for a required hold or the longest guaranteed hold within an angular budget.

\end{document}